\pdfoutput=1

\documentclass[10pt,twocolumn,letterpaper]{article}

\usepackage[pagenumbers]{cvpr} 

\usepackage{amsmath,amssymb,bm}
\usepackage{booktabs}
\usepackage{array}
\usepackage{multirow}
\usepackage{makecell}
\usepackage{tikz}
\usetikzlibrary{arrows.meta,positioning,calc}

\definecolor{cvprblue}{rgb}{0.21,0.49,0.74}
\usepackage[pagebackref,breaklinks,colorlinks,allcolors=cvprblue]{hyperref}

\newcommand{\ours}{U4DR}
\newcommand{\bM}{\mathbf{M}}
\newcommand{\bK}{\mathbf{K}}
\newcommand{\bR}{\mathbf{R}}
\newcommand{\bT}{\mathbf{T}}
\newcommand{\bo}{\mathbf{o}}
\newcommand{\bd}{\mathbf{d}}
\newcommand{\bP}{\mathbf{P}}
\newcommand{\bp}{\mathbf{p}}
\newcommand{\bA}{\mathbf{A}}
\newcommand{\bH}{\mathbf{H}}
\newcommand{\bS}{\mathbf{S}}
\newcommand{\bF}{\mathbf{F}}

\title{Unified 4D Reconstructor:\\Feed-Forward Dynamic Scene Reconstruction from Monocular Video with State Space Models}

\author{Masahiro Ogawa \qquad Qi An \qquad Atsushi Yamashita\\
The University of Tokyo}

\begin{document}
\twocolumn[{\renewcommand\twocolumn[1][]{#1}\maketitle
\begin{center}
\includegraphics{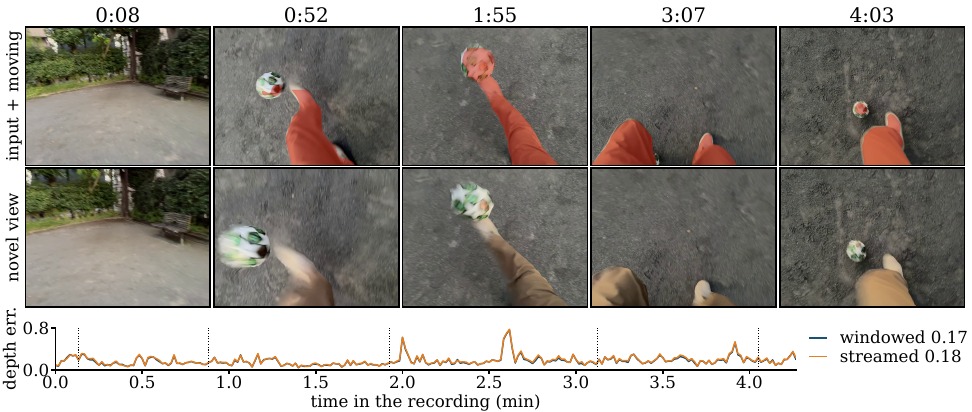}
\captionof{figure}{\textbf{Reconstruction of a 4-minute hand-held video.}
One frame near each minute of a held-out recording we captured with an iPhone and its LiDAR (2573 frames). Top: input with the predicted moving-object probability in red. Middle: the predicted depth and rays rendered from a novel camera, turned $10^\circ$ and moved 10\,cm sideways. Bottom: metric depth error $|\log(\hat D/D)|$ against the phone's LiDAR, per second over the whole recording, run windowed, 4 frames at a time (shown above), and streamed one frame per call (\cref{sec:streamexp}); dotted lines mark the frames shown. \ours{}-S (small variant), fine-tuned on six other sequences of the capture. The windowed and streamed curves almost overlap: streaming adds 5\% on average and the gap does not grow; the state therefore accumulates no error.}
\label{fig:teaser}
\end{center}
\vspace{1ex}}]

\begin{abstract}
Reconstructing a dynamic scene from video is usually split across separate systems for camera pose, depth, optical flow and segmentation, whose outputs must then be reconciled.
We present the Unified 4D Reconstructor (U4DR), a feed-forward network that reads a video clip and predicts, in one pass and in a shared world frame, everything a 4D reconstruction needs: metric depth, per-pixel viewing rays from which camera intrinsics and poses follow in closed form, semantic segmentation, optical flow and a moving-object mask.
All outputs are read from one frozen DINOv3 encoder and one shared decoder, and geometry is a single ray--depth representation, which makes the recovered cameras consistent with the predicted depth by construction.
Information is exchanged across frames by state-space layers instead of softmax attention.
Because their state has a fixed size, a model trained on short clips runs over an entire video one frame at a time, without windowing or retraining.
Because no dataset labels all five tasks, U4DR is trained on an 18-dataset mixture in which each dataset supervises only the labels it has, with the loss weights set automatically by gradient-norm balance.
On eight test datasets, against Depth-Anything-3, MoGe-3, Any4D and a public reimplementation of D4RT, U4DR attains the lowest mean absolute relative depth error (0.175, against 0.253 for the strongest competitor) and the most accurate point clouds.
\end{abstract}

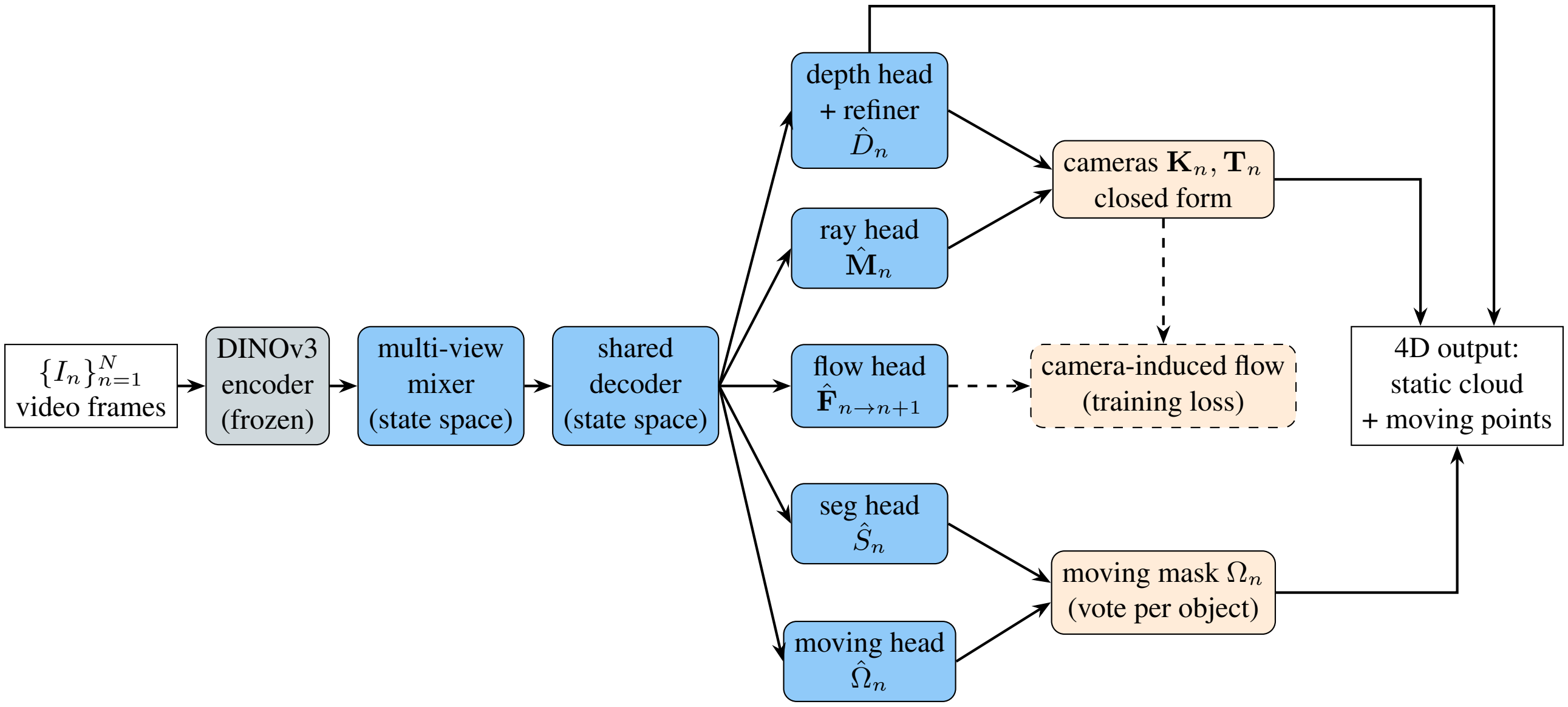
\begin{figure*}[t]
\centering
\definecolor{trncol}{HTML}{90CAF9}
\definecolor{frzcol}{HTML}{CFD8DC}
\begin{tikzpicture}[x=0.8cm,
  font=\small,
  io/.style={draw,minimum height=8mm,align=center},
  frozen/.style={draw,rounded corners,minimum height=8mm,align=center,fill=frzcol},
  train/.style={draw,rounded corners,minimum height=8mm,align=center,fill=trncol},
  closed/.style={draw,rounded corners,minimum height=7mm,align=center,fill=orange!15},
  arr/.style={-{Stealth[length=2mm]},thick}]
\node[io]     (img)  at (0,0)    {$\{I_n\}_{n=1}^N$\\video frames};
\node[frozen,right=3mm of img]  (back) {DINOv3\\encoder\\(frozen)};
\node[train,right=3mm of back]  (mix)  {multi-view\\mixer\\(state space)};
\node[train,right=3mm of mix]   (neck) {shared\\decoder\\(state space)};
\node[train,minimum width=17mm] (depth) at (10.6,3.0)  {depth head\\+ refiner\\$\hat D_n$};
\node[train,minimum width=17mm] (ray)   at (10.6,1.5)  {ray head\\$\hat{\bM}_n$};
\node[train,minimum width=17mm] (flow)  at (10.6,0)    {flow head\\$\hat{\bF}_{n\to n+1}$};
\node[train,minimum width=17mm] (seg)   at (10.6,-1.5) {seg head\\$\hat S_n$};
\node[train,minimum width=17mm] (movh)  at (10.6,-3.0) {moving head\\$\hat\Omega_n$};
\node[closed,minimum width=24mm] (pose) at (14.6,2.25) {cameras $\bK_n,\bT_n$\\closed form};
\node[closed,dashed,minimum width=24mm] (geo) at (14.6,0) {camera-induced flow\\(training loss)};
\node[closed,minimum width=24mm] (vote) at (14.6,-2.25) {moving mask $\Omega_n$\\(vote per object)};
\node[io,minimum width=22mm] (pc) at (18.6,0) {4D output:\\static cloud\\+ moving points};
\draw[arr] (img)--(back); \draw[arr] (back)--(mix); \draw[arr] (mix)--(neck);
\foreach \h in {depth,ray,flow,seg,movh} \draw[arr] (neck.east)--(\h.west);
\draw[arr] (depth.east)--([yshift=3pt]pose.west);
\draw[arr] (ray.east)--([yshift=-3pt]pose.west);
\draw[arr,dashed] (flow.east)--(geo.west);
\draw[arr,dashed] (pose.south)--(geo.north);
\draw[arr] (seg.east)--([yshift=3pt]vote.west);
\draw[arr] (movh.east)--([yshift=-3pt]vote.west);
\draw[arr] (pose.east) -| ([xshift=-4mm]pc.north);
\draw[arr] (vote.east) -| (pc.south);
\draw[arr] (depth.north) -- ++(0,0.5) -| ([xshift=4mm]pc.north);
\end{tikzpicture}
\caption{\textbf{Architecture of \ours{}.}
Gray: the frozen DINOv3 encoder. Blue: the only trained modules --- the multi-view mixer, the shared decoder and five light heads.
Orange: steps with no learned weights. Cameras are recovered in closed form from the predicted rays and depth; the dashed path exists only in training, where it ties the predicted flow to the flow the camera motion induces. One shared trunk thus gives every 4D output, with cameras consistent with depth by construction.}
\label{fig:pipeline}
\end{figure*}

\section{Introduction}
\label{sec:intro}

A 4D reconstruction of a video answers three questions for every frame: where the visible surfaces are (metric depth), where the camera is (intrinsics and pose in one world frame), and what moves (optical flow, which pixels belong to moving objects, and what those objects are).
These questions are usually answered by separate systems --- structure-from-motion for the cameras~\cite{colmap}, a monocular network for depth~\cite{dav2,moge3}, a flow network for motion~\cite{raft}, and a segmentation network for objects~\cite{mask2former} --- each trained on its own data with its own conventions.
Their outputs then have to be reconciled: a depth map in one scale, a pose in another, and a flow field that disagrees with both.
\Cref{fig:teaser} shows the alternative we pursue: one network that answers all three questions in one pass.

Recent feed-forward models, which reconstruct a scene in one forward pass of a trained network with no per-scene optimisation, removed part of this split.
Depth-Anything-3 (DA3)~\cite{da3} showed that one transformer predicting a per-pixel \emph{ray} and \emph{depth} can replace the geometry stack, because the cameras follow from the rays instead of being solved for separately.
Its scope is static geometry, however: moving content is noise to be averaged away.
Feed-forward 4D models such as Any4D~\cite{any4d} and D4RT~\cite{d4rt} add motion; however, they do not predict semantic segmentation and, like most multi-view transformers~\cite{vggt,dust3r}, they mix frames with softmax attention, whose cost grows with every frame added.
Per-scene methods~\cite{som,gs4d} reach high quality, although they optimise each video for minutes to hours.

We ask whether \emph{one} feed-forward network can produce every 4D output jointly, over a video of any length.
Two obstacles stand in the way.
First, no dataset labels depth, pose, flow, segmentation and motion together; a unified model must therefore learn from a mixture in which every member is missing most labels.
Second, softmax attention across frames makes the cost grow with the video.

Our Unified 4D Reconstructor (\ours{}, \cref{fig:pipeline}) addresses both.
A frozen DINOv3~\cite{dinov3} encoder, a trainable multi-view mixer and one shared decoder feed five light heads --- depth, ray, optical flow, segmentation and a moving-object probability --- and every clip trains the shared trunk through whatever labels it carries.
The mixer and the decoder use a state-space layer~\cite{mamba2,vssd} instead of softmax attention: it summarises all tokens into a state of fixed size, which allows a model trained on short clips to run over a whole video one frame at a time.
Our contributions are:
\begin{enumerate}
\item A unified 4D network that predicts metric depth, rays (hence cameras in closed form), segmentation, optical flow and a moving mask from one trunk, trained on an 18-dataset mixture in which each dataset supervises only the labels it has (\cref{sec:repr,sec:heads}).
\item State-space cross-frame mixing whose state does not grow with the sequence: a windowed checkpoint becomes a frame-by-frame streaming model with no retraining; on a 2\,573-frame video with LiDAR ground truth, streaming changes the depth error by $+5\%$ and adds no drift (\cref{sec:mixer,sec:stream}).
\item A loss with no hand-crafted weights: the depth loss is the geometric mean of four factors and is also the evaluation metric, and task weights are set automatically by gradient-norm balance (\cref{sec:training}).
\end{enumerate}
On eight test datasets, both \ours{} sizes have lower mean depth error and more accurate point clouds than DA3, MoGe-3~\cite{moge3}, Any4D and a public reimplementation of D4RT (\cref{sec:results}).

\section{Related Work}
\label{sec:related}

\subsection{Feed-forward 3D reconstruction}
DUSt3R~\cite{dust3r} regresses pointmaps for an image pair and needs a global alignment step for more views; VGGT~\cite{vggt} predicts cameras, depth and point tracks for many views at once, with softmax attention, whose cost grows quadratically with the number of tokens.
DA3~\cite{da3} reduces the output to a ray map and a depth map, from which cameras follow; we adopt this representation, whereas DA3 treats moving content as noise.
MapAnything~\cite{mapanything} predicts metric geometry from images and optional sensors, without motion or segmentation. CUT3R~\cite{cut3r} carries a persistent state across frames and reconstructs one pointmap per frame, also without flow or segmentation.
MoGe-3~\cite{moge3} is the reference for monocular depth detail; it reads one frame at a time.

\subsection{Feed-forward 4D reconstruction}
MonST3R~\cite{monst3r} fine-tunes a pointmap model on dynamic scenes but still aligns pairs by global optimisation, and MegaSaM~\cite{megasam} makes structure-from-motion robust to casual dynamic videos at the cost of per-video optimisation.
Any4D~\cite{any4d} predicts per-view depth, rays, poses and scene flow in metric units, and D4RT~\cite{d4rt} encodes a video into a global representation and decodes the 3D position of any pixel at any time; neither predicts segmentation, and both mix frames with softmax attention.
MoRe~\cite{more} adds motion-aware attention, and Geo4D~\cite{geo4d} repurposes a video generator, whose iterative denoising is slower than one forward pass.
\ours{} predicts segmentation and a moving mask beside the geometry, and mixes frames with a fixed-size state.

\subsection{Per-scene 4D reconstruction}
Dynamic radiance fields~\cite{nsff}, dynamic Gaussians~\cite{gs3d,dyn3dgs,gs4d} and Shape-of-Motion~\cite{som} fit each video for minutes to hours from depth, tracks or masks of other systems; they are a quality reference rather than a competitor here.

\subsection{State-space models in vision}
Mamba~\cite{mamba} and its structured-state-space-duality form~\cite{mamba2} replace softmax attention with a recurrence of fixed state; Mamba-3~\cite{mamba3} refines its discretisation.
Vision variants scan images in several orders~\cite{vim,vmamba}, VSSD~\cite{vssd} removes the causal mask, and Mamba-3 has been applied to 3D point tracking~\cite{ssmtrack}.
We build the mixer and the decoder on the non-causal form, with the second state pool of~\cite{ssmtrack} and a frame-aware 2D rotary encoding~\cite{rope}.

\section{Method}
\label{sec:method}

\subsection{Inputs and outputs}
\label{sec:outputs}

\ours{} is a feed-forward map, with trainable parameters $\theta$, from $N$ frames $I_n$ of size $H\times W$ to per-frame outputs,
\begin{equation}
f_\theta:\{I_n\}_{n=1}^{N}\mapsto\big\{\hat D_n,\ \hat{\bM}_n,\ \hat S_n,\ \hat{\bF}_{n\to n+1},\ \hat\Omega_n\big\}_{n=1}^{N},
\label{eq:map}
\end{equation}
where $\hat D_n\in\mathbb{R}_{>0}^{H\times W}$ is depth, $\hat{\bM}_n\in\mathbb{R}^{H\times W\times 6}$ the ray map (a ray origin and direction per pixel), $\hat S_n$ logits over $K=230$ semantic classes (the union of the 133 COCO-panoptic~\cite{coco} and 150 ADE20K~\cite{ade20k} classes, shared classes merged), $\hat{\bF}_{n\to n+1}$ the forward optical flow and $\hat\Omega_n\in[0,1]^{H\times W}$ the moving-object probability.
Cameras, the point cloud and the 4D output are deterministic functions of these (\cref{fig:pipeline}).

\subsection{Ray--depth geometry}
\label{sec:repr}

Following DA3~\cite{da3}, every pixel $(u,v)$ of frame $n$ carries a ray $\bM_n(u,v)=(\bo_n,\bd_n(u,v))$ (channels 1--3 and 4--6): the camera centre $\bo_n$ in the shared world frame and the world-frame viewing direction
\begin{equation}
\bd_n(u,v)=\bR_n^{\top}\bK_n^{-1}[u,v,1]^{\top},
\label{eq:ray}
\end{equation}
with intrinsics $\bK_n$ and world-to-camera rotation $\bR_n$.
Because the third coordinate of $\bK_n^{-1}[u,v,1]^\top$ is $1$, the world point seen at a pixel is the single multiply-add
\begin{equation}
\bP_n(u,v)=\bo_n+\hat D_n(u,v)\,\bd_n(u,v),
\label{eq:point}
\end{equation}
where $\hat D_n$ is $z$-depth.
Stacking \cref{eq:point} over all frames gives one point cloud already in one world frame; multi-frame consistency is thus a property of the target and not an extra loss.
The world frame is fixed by the first camera of the clip.

\paragraph{Cameras in closed form.}
By \cref{eq:ray} the predicted directions are a linear function of the homogeneous pixel coordinate $\bp$ (normalised about the image centre), $\hat\bd_n\sim\bA_n\bp$ with $\bA_n\propto\bR_n^\top\bK_n'^{-1}$, where $\bK_n'$ is the intrinsic matrix in these normalised coordinates.
We fit $\bA_n$ by least squares weighted by the ray head's per-pixel confidence $\hat c^{M}_n$ (\cref{sec:heads}), $\Lambda=\mathrm{diag}(\hat c^{M}_n)$, with a small ridge $\epsilon$,
\begin{equation}
\bA_n^{\top}=\big(\mathrm{P}^{\top}\Lambda\mathrm{P}+\epsilon\mathbf{I}\big)^{-1}\mathrm{P}^{\top}\Lambda\hat{\mathrm{D}}_{\mathrm{dir}},
\label{eq:lsfit}
\end{equation}
where the rows of $\mathrm{P}$ and $\hat{\mathrm{D}}_{\mathrm{dir}}$ are $\bp^\top$ and $\hat\bd^\top$ over the pixels.
DA3 fits this relation with RANSAC; our single linear solve needs no sampling iterations and, unlike the choice of a RANSAC hypothesis, is differentiable, while the weights suppress unreliable rays (sky, moving content).
An RQ decomposition of $\bA_n^{-1}$ then separates intrinsics from rotation,
\begin{equation}
\bA_n^{-1}=\bK_n'\bR_n,\qquad \bK_n'\ \text{upper triangular},\ \bR_n\in SO(3),
\label{eq:rq}
\end{equation}
and the camera centre is the weighted mean of the predicted per-pixel origins $\hat\bo_n(u,v)$, $\hat\bo_n=\sum_{u,v}\hat c^M_n\hat\bo_n(u,v)/\sum_{u,v}\hat c^M_n$, with world-to-camera translation $\hat{\mathbf t}_n=-\hat\bR_n\hat\bo_n$.
Because the solver is differentiable, a camera loss reaches the ray head through it without a pose head.

\subsection{Cross-frame mixing with state-space layers}
\label{sec:mixer}

\paragraph{Frozen encoder, trainable mixer.}
Each frame is encoded by a frozen DINOv3 vision transformer (ViT)~\cite{dinov3}.
Our training set ($\sim\!10^5$ images) is four orders of magnitude smaller than DINOv3's pre-training corpus. Instead of fine-tuning the encoder as DA3 does, we therefore add a separate trainable mixer of six pre-norm blocks.
Blocks alternate between two groupings of the same operator: \emph{intra-frame} blocks mix the tokens of one frame, and \emph{inter-frame} blocks mix the tokens of all frames concatenated, which is what exchanges geometry between views.
Each residual branch carries a LayerScale gate initialised to zero, so that the mixer starts as the identity.

\begin{figure}[t]
\centering
\begin{tikzpicture}[font=\small,
  pool/.style={draw,rounded corners,fill=blue!12,minimum width=11mm,minimum height=7mm,align=center},
  arr/.style={-{Stealth[length=1.6mm]}}]
\node[anchor=west] at (-0.2,2.55) {(a) window of $N$ frames, \cref{eq:twopool}};
\foreach \f/\x in {1/0,2/1.2,3/2.4} {
  \draw (\x-0.2,1.65) rectangle (\x+0.8,2.05);
  \foreach \k in {1,2,3} \draw (\x-0.2+\k*0.25,1.65) -- ++(0,0.4);
  \node at (\x+0.3,1.45) {frame \f};}
\node[pool] (h1) at (4.6,2.15) {$\bH^{(1)}$};
\node[pool] (h2) at (4.6,1.35) {$\bH^{(2)}$};
\draw[arr] (3.25,1.85) -- (h1.west);
\draw[arr] (3.25,1.85) -- (h2.west);
\node[align=left,anchor=west] at (5.25,1.75) {read by\\$\mathbf{C}^{(1)}_t,\mathbf{C}^{(2)}_t$};
\node[anchor=west] at (-0.2,0.6) {(b) stream, one frame per call, \cref{eq:stream}};
\node[pool] (s0) at (0.4,-0.25) {$\bS_{t-1}$};
\node[draw,circle,inner sep=1pt] (plus) at (2.6,-0.25) {$+$};
\draw (2.1,-1.25) rectangle (3.1,-0.85);
\foreach \k in {1,2,3} \draw (2.1+\k*0.25,-1.25) -- ++(0,0.4);
\node at (3.65,-1.05) {frame $t$};
\node[pool] (s1) at (4.6,-0.25) {$\bS_t$};
\draw[arr] (s0) -- node[above]{$\gamma_h\mathbf{R}$} (plus);
\draw[arr] (2.6,-0.85) -- (plus);
\draw[arr] (plus) -- (s1);
\draw[arr] (s1.south) -- ++(0,-0.75) node[below]{read by frame $t$};
\end{tikzpicture}
\caption{\textbf{Windowed and streaming modes of the multi-view mixer.}
Each cell of a frame is one token. (a) In a window, every token adds $m_j\mathbf{B}_j\mathbf{V}_j^\top$ to two pools, and every token reads both through its own queries.
(b) In streaming, the pool of the previous frames is decayed by $\gamma_h$ and shifted by the rotary row offset $\mathbf{R}$, and the tokens of the new frame are added; the frame then reads the updated state. In both modes the state has a size independent of the number of frames.}
\label{fig:operator}
\end{figure}
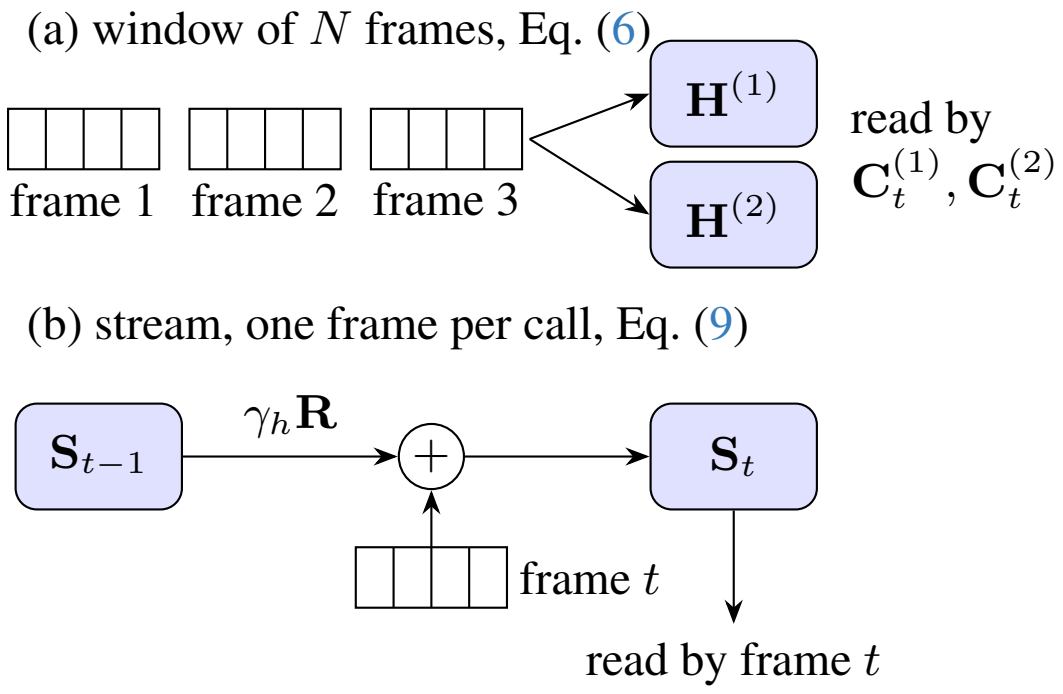

\paragraph{Operator.}
Softmax attention forms an explicit $T\times T$ matrix over $T$ tokens.
Structured state-space duality~\cite{mamba2} writes a selective state-space model as linear attention with a decay mask $\mathbf{L}$, $\mathbf{Y}=(\mathbf{L}\odot\mathbf{C}\mathbf{B}^\top)\mathbf{V}$, where $\mathbf{Y}$ are the output tokens, $\mathbf{B},\mathbf{C}\in\mathbb{R}^{T\times r}$ per-token state projections of state size $r$ and $\mathbf{V}\in\mathbb{R}^{T\times d}$ the values; row $j$ of each, e.g.\ $\mathbf{B}_j$, $\mathbf{V}_j$, belongs to token $j$.
Images are not causal; following VSSD~\cite{vssd}, we therefore drop the decay ($\mathbf{L}=\mathbf{1}\mathbf{1}^\top$) and absorb a per-token positive scalar $m_t$ into $\mathbf{B}$.
The sequence then collapses into one state of size $r\times d$, read by every token.
Because a single scalar per token cannot express how two tokens relate, we keep two pools~\cite{ssmtrack}, read by independently projected queries (\cref{fig:operator}):
\begin{equation}
\mathbf{Y}_t=\mathbf{C}^{(1)\top}_t\bH^{(1)}+\mathbf{C}^{(2)\top}_t\bH^{(2)},\quad
\bH^{(k)}=\sum_{j} m^{(k)}_j\mathbf{B}_j\mathbf{V}_j^{\top}.
\label{eq:twopool}
\end{equation}
$\mathbf{Y}_t$ is the output of token $t$, $\bH^{(k)}\in\mathbb{R}^{r\times d}$ pool $k$ summed over the $T$ tokens, and $\mathbf{C}^{(k)}_t$, $m^{(k)}_j$ its query and scalar.
With a shared query the two terms would factor back into one pool; the independently projected second query is what adds capacity.
The cost is $O(Trd)$ time and $O(rd)$ memory, independent of $T$.

\paragraph{Position encoding.}
\Cref{eq:twopool} sums over $j$ with no dependence on $|t-j|$; it is therefore invariant to the token order, and position must be encoded explicitly: a 2D rotary position encoding (RoPE)~\cite{rope} applied to $\mathbf{B},\mathbf{C}$ is its only source of relative position.
Because DINOv3 gives every frame the same positional embedding, inter-frame blocks shift each frame $v$ to its own band of rows, $\mathrm{pos}=(y+v\,g,\,x)$ with $g$ the patch-grid height, stacking the frames like tiles of one tall image; the same patch $(y,x)$ in two frames is then $g$ rows apart rather than at one position, and the mixer can tell which frame a token comes from.

\paragraph{Decoder.}
Four intermediate token maps of the encoder are reassembled into a feature pyramid as in DPT~\cite{dpt} and fused by four blocks of the same operator, followed by a GroupNorm; this shared per-pixel feature feeds every head.

\subsection{Heads}
\label{sec:heads}

Each head is two convolutions on the shared feature, upsampled bilinearly.
\textbf{Depth} is $\hat D=\exp(z_D)$, i.e., the network regresses log-depth.
A small \textbf{refiner} then sharpens depth edges: it iterates a $3\times3$ residual update on log-depth in which a neighbour contributes only if its log-depth is within a tolerance of the centre's, the 2D equivalent of the submanifold 3D convolution of MoGe-3~\cite{moge3}.
The \textbf{ray} head predicts $\hat\bM_n$; depth and ray carry confidences $\hat c=\exp(z_c)+1$.
\textbf{Optical flow} needs a matching signal that concatenated features do not expose; as in RAFT and PWC-Net~\cite{raft,pwcnet}, the head therefore reads a local correlation volume of $\ell_2$-normalised features between frames $n$ and $n{+}1$, together with the volumes of the preceding pairs as motion history.
\textbf{Segmentation} predicts the $K$ classes of \cref{sec:outputs}, into which every dataset's labels are remapped.
The \textbf{moving head} predicts a per-pixel probability from the same feature; because it needs no geometry, it is trained on every clip with a motion mask, including video-segmentation data with no depth.
At inference its decision is voted per object: a connected component of a thing class is labelled moving when enough of its pixels are predicted as moving, which gives the mask the segmentation's boundaries, as in~\cite{foemoving}.

\paragraph{Geometric flow consistency.}
Geometry ties flow to the camera: for a static point, the optical flow must equal the flow induced by camera motion,
\begin{equation}
\hat{\bF}^{\mathrm{geo}}_{n\to n+1}(u,v)=\pi\big(\bK_{n+1}(\bR_{n+1}\bP_n(u,v)+\mathbf{t}_{n+1})\big)-(u,v),
\label{eq:camflow}
\end{equation}
with $\bP_n$ from \cref{eq:point} and $\pi$ the perspective division.
With $\Omega^{\mathrm{geo}}\in[0,1]$ a geometric moving probability (the larger of the reprojection residual $\|\hat{\bF}-\hat{\bF}^{\mathrm{geo}}\|$ and the Sampson epipolar distance, through a soft gate) and $\bar\Omega=1-\Omega^{\mathrm{geo}}$ the static weight of pixel $p$, we penalise
\begin{equation}
\mathcal{L}_{\mathrm{gfc}}=\frac{1}{\sum_p\bar\Omega(p)}\sum_{p}\bar\Omega(p)\,\rho\big(\hat{\bF}_{n\to n+1}(p)-\hat{\bF}^{\mathrm{geo}}_{n\to n+1}(p)\big),
\label{eq:gfc}
\end{equation}
with $\rho(x)=\sqrt{x^2+10^{-6}}$ the Charbonnier penalty~\cite{charbonnier}, a smooth $\ell_1$ that is robust to outliers; it makes flow, depth and cameras agree.
Where they disagree on moving pixels, the residual is the object's scene flow.

\subsection{Streaming a video through the state}
\label{sec:stream}

\ours{} comes in two variants, \ours{}-S (small) and \ours{}-L (large), which differ in encoder size (\cref{sec:protocol}) and are trained on clips of $N=2$ and $N=4$ frames.
Run \emph{windowed}, as trained, the model reads independent windows of $N$ frames; we want to run the trained model over a whole video, one frame at a time, in constant memory and without retraining.
\Cref{eq:twopool} allows this: its pool is a sum over tokens and can therefore be built up frame by frame (\cref{fig:operator}(b)).
After frame $t$, the state $\bS^{(k)}_t$ of pool $k$ is the decayed previous state plus, for each token $j$ in the set $\mathcal{T}_t$ of the frame's tokens, its state projection $\mathbf{B}_j$ times its value $\mathbf{V}_j$ (\cref{sec:mixer}),
\begin{equation}
\bS^{(k)}_t=\gamma_h\mathbf{R}\,\bS^{(k)}_{t-1}+\sum_{j\in\mathcal{T}_t}m^{(k)}_j\mathbf{B}_j\mathbf{V}_j^\top,\qquad
z_t=\gamma_h z_{t-1}+1,
\label{eq:stream}
\end{equation}
starting from $\bS^{(k)}_0=\mathbf{0}$, $z_0=0$, and each token $i$ of frame $t$ outputs $\mathbf{Y}_i=\tfrac{N}{z_t}\sum_k\mathbf{C}^{(k)\top}_i\bS^{(k)}_t$.
Three terms keep this output what the trained weights expect.
The decay $\gamma_h\in(0,1]$ of head $h$ lets old frames fade; with the constant $\gamma_h=1-1/N$ the state weights about $N$ recent frames, and at the last frame of a clip \cref{eq:stream} reproduces \cref{eq:twopool}.
The rotation $\mathbf{R}$ shifts the stored state back by one frame's band of $g$ rows (\cref{sec:mixer}), keeping positions within the range seen in training.
The normaliser $z_t$, a decayed frame count, rescales the read to that of an $N$-frame clip.
Streaming therefore reuses the weights trained on short clips unchanged, with no retraining, and its state stays $0.6$\,MB (\ours{}-S) or $3.9$\,MB (\ours{}-L) however long the video is (tested in \cref{sec:streamexp}).

\subsection{Training}
\label{sec:training}

\paragraph{Partial labels.}
Each clip contributes only the loss terms its labels support (\cref{tab:data}).
The objective is $\mathcal{L}=\sum_j w_j\mathcal{L}_j$ over depth, ray, camera, segmentation, flow, geometric consistency and the two moving-mask terms.

\paragraph{Depth loss.}
Depth is graded by four dimensionless factors that compare the predicted depth $\hat Z$ with the truth $Z$.
Three of them look at pixel pairs: each pixel $p$ is paired with the pixel $q$ that lies $s$ pixels to its right and the one $s$ pixels below it, for $s\in\{1,2,4,\dots,128\}$, from neighbouring pixels to pixels across a whole object; $\Delta\hat\bP=\hat\bP(q)-\hat\bP(p)$ is the predicted 3D vector from $p$'s point to $q$'s on the true rays, $\Delta\bP$ the true one, and $\Delta\log Z=\log Z(q)-\log Z(p)$.
Each factor is a mean over valid pixels or pairs:
\emph{logdepth} $\mathcal{L}_{\mathrm{log}}$, the log error $\log\hat Z-\log Z$ decomposed into a $2\times$ Laplacian pyramid, with one equal vote per level for its mean absolute value and one for its global mean, taken without rescaling the prediction and hence the only factor that checks absolute scale;
\emph{depth angle} $\mathcal{L}_{\mathrm{ang}}=1-\cos\angle(\Delta\hat\bP,\Delta\bP)$, zero when the predicted surface between $p$ and $q$ runs in the true direction;
\emph{depth length} $\mathcal{L}_{\mathrm{len}}=\big||\Delta\log\hat Z|-|\Delta\log Z|\big|$, the error in how much the depth changes from $p$ to $q$;
and \emph{depth normal} $\mathcal{L}_{\mathrm{nor}}$, the angle between predicted and true surface normals.
They are combined by their geometric mean over the set $\mathcal{K}\subseteq\{\mathrm{log},\mathrm{ang},\mathrm{len},\mathrm{nor}\}$ of the $m=|\mathcal{K}|$ factors a clip supports,
\begin{equation}
G=\Big(\prod_{k\in\mathcal{K}}\mathcal{L}_k\Big)^{1/m},\qquad
\frac{\partial G}{\partial\theta}=\frac{G}{m}\sum_{k\in\mathcal{K}}\frac{1}{\mathcal{L}_k}\frac{\partial\mathcal{L}_k}{\partial\theta}.
\label{eq:G}
\end{equation}
The gradient follows from differentiating $\log G=\frac{1}{m}\sum_{k}\log\mathcal{L}_k$.
By \cref{eq:G}, rescaling a factor by $c$ rescales $G$ by $c^{1/m}$ for every prediction alike; hence no weight between factors can change which prediction is better; each factor's gradient is scaled by the inverse of its value, which is the uncertainty weighting of~\cite{kendall} at its optimal scales.
The evaluation computes $G$ with the same code; checkpoints are therefore selected on the quantity they minimise.

\paragraph{Other terms.}
Rays use the confidence-weighted $\ell_1$ of DA3, $c|r|-\lambda_c\log c$, with ray error $r$, confidence $c$ and $\lambda_c=0.1$; the camera term is an $\ell_1$ on the recovered extrinsics; segmentation is cross-entropy; flow is the end-point error where flow ground truth exists and a self-supervised photometric plus edge-aware smoothness loss~\cite{backtobasics,uflow} otherwise; and the moving terms are binary cross-entropies on $\Omega^{\mathrm{geo}}$ and the moving head.

\paragraph{Gradient-norm balance.}
The terms are in unrelated units --- nats, pixels, dimensionless --- and with hand-set weights the influence of each task on the network would depend on an arbitrary choice of unit.
We instead give every term the same gradient magnitude on the trainable parameters $\theta$, in the spirit of GradNorm~\cite{gradnorm}.
The gradient norm of a term is linear in its weight; a single rescaling therefore brings it to a common target $\gamma$:
\begin{equation}
w_j\leftarrow w_j\,\frac{\gamma}{\|\bm g_j\|},\qquad \bm g_j=\nabla_\theta\,(w_j\mathcal{L}_j),
\label{eq:balance}
\end{equation}
re-measured every 1000 steps over a 10-step window.

\begin{table}[t]
\centering
\caption{\textbf{Labels of the training datasets.} Members grouped by the labels they carry. Most carry only one or two labels; each member therefore activates only the loss terms its labels support.}
\label{tab:data}
\footnotesize
\setlength{\tabcolsep}{3pt}
\begin{tabular}{@{}>{\raggedright\arraybackslash}p{0.44\linewidth}ccccc@{}}
\toprule
members & depth & cam. & seg & flow & mov.\\
\midrule
VKITTI2~\cite{vkitti2} & \checkmark & \checkmark & \checkmark & \checkmark & \checkmark\\
\specialrule{0.2pt}{1pt}{1pt}
Sintel~\cite{sintel}, Spring~\cite{spring}, \mbox{MOVi-F}~\cite{kubric} & \checkmark & \checkmark & & \checkmark & \checkmark\\
\specialrule{0.2pt}{1pt}{1pt}
KITTI-2015~\cite{kitti15} & \checkmark & & & \checkmark & \checkmark\\
\specialrule{0.2pt}{1pt}{1pt}
ScanNet++~\cite{scannetpp}, Waymo~\cite{waymo}, DyCheck~\cite{dycheck}, TartanAir~\cite{tartanair} & \checkmark & \checkmark & & & \\
\specialrule{0.2pt}{1pt}{1pt}
KITTI~\cite{kitti} & & \checkmark & & & \\
\specialrule{0.2pt}{1pt}{1pt}
HD1K~\cite{hd1k} & & & & \checkmark & \\
\specialrule{0.2pt}{1pt}{1pt}
DAVIS~\cite{davis}, FBMS~\cite{fbms}, MOSE~\cite{mose}, YouTube-VOS~\cite{ytvos}, SegTrack\,v2~\cite{segtrack} & & & & & \checkmark\\
\specialrule{0.2pt}{1pt}{1pt}
ADE20K~\cite{ade20k}, COCO~\cite{coco} & & & \checkmark & & \\
\bottomrule
\end{tabular}
\end{table}

\paragraph{Schedule.}
The encoder is frozen throughout; the mixer, the decoder, the heads and the refiner train jointly with peak learning rate $10^{-5}$ ($20\times$ for the refiner), 500 warm-up steps and cosine decay, batch size 1, on one 16\,GB GPU.
Each clip keeps its own aspect ratio, fitted to the closest of a fixed pool of grids and padded, never stretched.
Half the clips are re-rendered, image and depth together, from a camera rotated by up to $3^\circ$ per axis and moved by up to 2\% of the median depth.
For \ours{}-S, each clip is also served at $0.5$, $0.71$ or $1$ of its grid in each dimension (a quarter, half or all of its token budget).
\ours{}-S uses a DINOv3 ViT-S/16 encoder (21.6\,M frozen, 14.6\,M trained parameters, size-matched to DA3-S); \ours{}-L uses ViT-H+/16 (840\,M frozen, 170\,M trained).

\section{Experiments}
\label{sec:experiments}

\begin{figure*}[t]
\centering
\includegraphics[width=\linewidth]{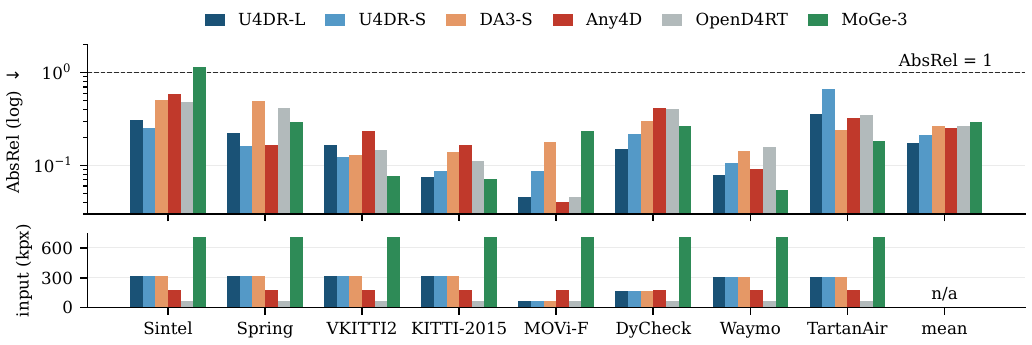}
\caption{\textbf{Depth error per test dataset at native ground-truth resolution.}
Top: absolute relative error (AbsRel) per test dataset (log scale); dashed: AbsRel\,$=1$, where the error equals the depth.
Bottom: the input each method reads (kilopixels per frame), which spans $11\times$.
MoGe-3 is best on four datasets but exceeds 1 on Sintel; both \ours{} sizes stay below 0.67 everywhere and have the lowest mean.}
\label{fig:native}
\end{figure*}

\begin{table*}[t]
\centering
\caption{\textbf{Depth and point-cloud accuracy on the test datasets.}
Means over the members that support each metric (count in brackets). Bold: best. \ours{} is most accurate on surface position, metric scale and the point cloud, whereas MoGe-3 is most accurate on boundaries and under the objective $G$.}
\label{tab:main}
\footnotesize
\begin{tabular}{@{}llcccccc@{}}
\toprule
 & metric & \ours{}-L & \ours{}-S & DA3-S & Any4D & OpenD4RT & MoGe-3\\
\midrule
\multirow{4}{*}{surface position}
 & AbsRel $\downarrow$ (8) & \textbf{0.175} & 0.213 & 0.265 & 0.253 & 0.265 & 0.292\\
 & LogErr $\downarrow$ (8) & \textbf{0.183} & 0.189 & 0.346 & 0.251 & 0.322 & 0.284\\
 & $\delta_{1.25}$ $\uparrow$ (8) & \textbf{0.764} & 0.742 & 0.629 & 0.726 & 0.645 & 0.685\\
 & logdepth, metric $\downarrow$ (8) & \textbf{0.054} & 0.057 & 0.290$^\dagger$ & 0.098 & 0.217 & 0.105\\
\midrule
\multirow{2}{*}{fine detail}
 & $\delta_{1.05}$ $\uparrow$ (8) & \textbf{0.327} & 0.280 & 0.238 & 0.317 & 0.239 & 0.316\\
 & boundary F1 $\uparrow$ (3) & 0.054 & 0.057 & 0.041 & 0.041 & 0.039 & \textbf{0.141}\\
\midrule
\multirow{2}{*}{point cloud}
 & Chamfer (m) $\downarrow$ (7) & 0.916 & \textbf{0.817} & 2.661 & 1.221 & 2.023 & 1.213\\
 & F-score $\uparrow$ (7) & \textbf{0.575} & 0.560 & 0.356 & 0.424 & 0.380 & 0.452\\
\midrule
objective & $G$ $\downarrow$ (8) & 0.143 & 0.154 & 0.231$^\dagger$ & 0.168 & 0.227 & \textbf{0.131}\\
\bottomrule
\end{tabular}

\smallskip\parbox{0.8\linewidth}{\footnotesize $^\dagger$DA3-S predicts depth up to scale; it is therefore penalised on metric logdepth and $G$ for a scale it does not claim.}
\end{table*}

\begin{figure*}[t]
\centering
\includegraphics[width=\linewidth]{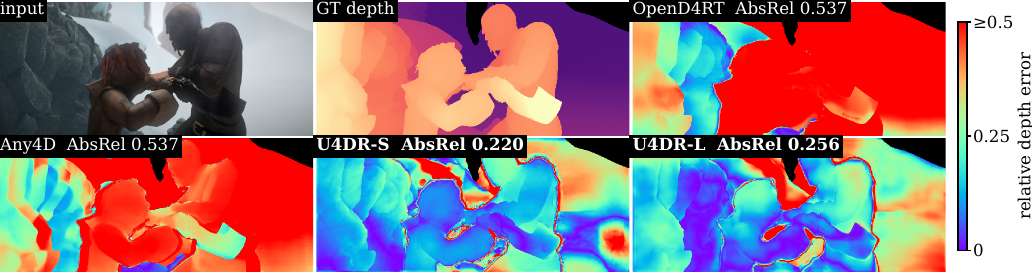}
\caption{\textbf{Relative depth error on a dynamic Sintel frame.}
Error $|\hat d-d|/d$ (median-scaled) on the frame where \ours{} has its largest margin, labelled with each method's AbsRel there; black: no ground truth. Over all 12 Sintel clips, \ours{}-S has about half the AbsRel of OpenD4RT and Any4D (0.254; 0.479, 0.585).}
\label{fig:sintel}
\end{figure*}

\subsection{Protocol}
\label{sec:protocol}

\paragraph{Test data.}
Where a dataset's owner publishes a test split we use it; otherwise 10\% of its sequences, ranked by a fixed hash of the sequence identifier, are withheld permanently.
The split is by sequence, which keeps near-duplicate frames on one side of it, and it was fixed before the scored checkpoints were trained.
We score the eight members with depth ground truth (Sintel, Spring, VKITTI2, KITTI-2015, MOVi-F, DyCheck, Waymo, TartanAir), each on 12 clips of 4 consecutive frames (48 frames), from one test sequence except for KITTI-2015 (12) and MOVi-F (2).

\paragraph{Scoring at ground-truth resolution.}
Each method reads at the resolution it chooses; its predicted depth is then resized (interpolated in log space) to the native resolution of the ground truth, which is never resized, and every method is thus scored on the same pixels.
The absolute relative error (AbsRel), the mean absolute log error $|\log(\hat D/D)|$ (LogErr), the fraction of pixels whose depth ratio is within $\tau$ ($\delta_\tau$) and boundary F1~\cite{moge3} are computed after per-clip median scaling, as the baselines report them; logdepth and $G$ (\cref{eq:G}) are computed on metric depth without alignment.
Point clouds are scored by Chamfer distance and an F-score whose threshold is 5\% of each ground-truth cloud's extent.

\paragraph{Baselines.}
DA3-S~\cite{da3} runs in our evaluation code at the same input size as \ours{}; Any4D~\cite{any4d}, OpenD4RT (the public reimplementation of D4RT~\cite{d4rt}) and MoGe-3 ViT-L~\cite{moge3} run with their released code and weights at their own input sizes. All read the same image files.
The input each method reads spans $11\times$ (\cref{fig:native}, lower panel); MoGe-3 reads $2.2\times$ more pixels than \ours{}-L, although only one frame at a time.

\subsection{Comparison with feed-forward methods}
\label{sec:results}

\Cref{fig:native} and \cref{tab:main} compare every method under one protocol.

\paragraph{Surface position.}
\ours{}-L and \ours{}-S have the two lowest means on every metric that scores a depth value: AbsRel 0.175 and 0.213 against 0.253 for the best baseline (Any4D), and likewise for LogErr and $\delta_{1.25}$.
The small model is size-matched to DA3-S and lowers its AbsRel by 20\%.
\Cref{fig:sintel} shows where that error lies on Sintel, where the 4D baselines misplace whole figures.
Per dataset, \ours{} is best on three datasets and MoGe-3 on four (\cref{fig:native}); MoGe-3 reaches AbsRel 1.156 on Sintel, whereas \ours{}-L is never the worst of the six.

\paragraph{Metric scale.}
The median-aligned metrics remove absolute scale, whereas logdepth retains it.
On logdepth, \ours{}-L and \ours{}-S score 0.054 and 0.057 against 0.098 for Any4D and 0.105 for MoGe-3, whose released checkpoint also predicts metric depth; the metric error of MoGe-3 is $1.9\times$ that of \ours{}-L.

\paragraph{Fine detail and edges.}
At $\delta_{1.05}$, \ours{}-L, Any4D and MoGe-3 lie within 0.011 of one another (0.327, 0.317, 0.316); the boundary F1 of MoGe-3 is about $2.5\times$ that of \ours{}.
Under the objective $G$, MoGe-3 is 8\% below \ours{}-L (0.131 against 0.143), outside the 95\% interval of a same-clip bootstrap: MoGe-3 has the lower depth-angle and depth-normal errors and \ours{}-L the lower logdepth and depth-length errors; \ours{} therefore places the surface more accurately and orients it less accurately.

\paragraph{Point clouds.}
Both \ours{} sizes give the most accurate point clouds: F-score 0.575 and 0.560 against 0.452 for MoGe-3, and Chamfer distance 0.92\,m and 0.82\,m against 1.21\,m.
The cloud combines depth with the recovered cameras; this score therefore tests the geometry of \cref{sec:repr} end to end.

\paragraph{Per-scene optimisation.}
Shape-of-Motion~\cite{som} can only be scored on the one test sequence with contiguous video and depth (Sintel \emph{ambush\_5}), and it is given a ground-truth motion mask.
It reaches AbsRel 0.364 there, against 0.254 for \ours{}-S and 0.307 for \ours{}-L, which predict their own masks in one pass.

\subsection{All outputs from one model}
\label{sec:alltasks}

\begin{table}[t]
\centering
\caption{\textbf{Accuracy of every output.} Same clips and ground truth as \cref{tab:main}; means over the members with each label (depth 8, pose 7, flow 5, seg 1). Pose: area under the recall curve of rotation error at $3^\circ$ (AUC@$3^\circ$); flow: end-point error (EPE, in ground-truth pixels) and outlier rate (Fl); seg: mean intersection-over-union (mIoU), 230 classes. One forward pass gives every output, and only on pose is DA3-S more accurate.}
\label{tab:alltasks}
\footnotesize
\setlength{\tabcolsep}{3.5pt}
\begin{tabular}{@{}lccccc@{}}
\toprule
 & AbsRel$\downarrow$ & pose$\uparrow$ & EPE$\downarrow$ & Fl$\downarrow$ & mIoU$\uparrow$\\
\midrule
\ours{}-S & 0.213 & 0.734 & 9.70 & \textbf{46.2\%} & 0.506\\
\ours{}-L & \textbf{0.175} & 0.733 & \textbf{8.75} & 47.3\% & \textbf{0.590}\\
DA3-S & 0.265 & \textbf{0.859} & --- & --- & ---\\
\bottomrule
\end{tabular}
\end{table}

\Cref{tab:alltasks} reports the remaining outputs.
From the same forward pass that produces the depth of \cref{tab:main}, at 17.2 frames per second for \ours{}-S on one 16\,GB GPU, the two models predict flow to about 9--10\,px on the ground-truth grid and segment 230 classes. Pose is the one output on which DA3-S is more accurate (AUC@$3^\circ$ 0.734 and 0.733 against 0.859).
We do not claim these are competitive with specialised flow or segmentation networks.

\subsection{Streaming}
\label{sec:streamexp}

\begin{table}[t]
\centering
\caption{\textbf{Depth error of windowed and streamed inference.} AbsRel of one \ours{}-L checkpoint (an earlier run than in \cref{tab:main}), windowed and streamed (\cref{eq:stream}). The mean changes by $-0.7\%$; streaming therefore replaces the window without retraining.}
\label{tab:stream}
\footnotesize
\setlength{\tabcolsep}{4pt}
\begin{tabular}{@{}lccc@{}}
\toprule
dataset & windowed (4 frames) & streamed (1 frame/call) & change\\
\midrule
Sintel & 0.243 & 0.242 & $-0.5\%$\\
Spring & 0.191 & 0.185 & $-3.1\%$\\
VKITTI2 & 0.133 & 0.127 & $-4.7\%$\\
KITTI-2015 & 0.072 & 0.079 & $+9.0\%$\\
MOVi-F & 0.087 & 0.088 & $+0.8\%$\\
DyCheck & 0.198 & 0.189 & $-4.7\%$\\
Waymo & 0.088 & 0.090 & $+2.4\%$\\
TartanAir & 0.403 & 0.407 & $+1.1\%$\\
\midrule
mean & 0.177 & 0.176 & $-0.7\%$\\
\bottomrule
\end{tabular}
\end{table}

We convert a windowed \ours{}-L checkpoint to the streaming read of \cref{sec:stream}, initialising $\gamma_h=1-1/N=0.75$, and score both on the same clips (\cref{tab:stream}).
The mean AbsRel changes by $-0.7\%$, and by at most $+9.0\%$ on one dataset (KITTI-2015).

We then streamed \ours{}-S over the 2\,573-frame recording of \cref{fig:teaser}. Against the LiDAR, its metric depth error is 0.176, against 0.167 for the same checkpoint run windowed ($+5\%$). Both err more in the second half (windowed $0.148\to0.190$, streamed $0.154\to0.200$); since windows carry nothing over, the rise comes from harder frames, not from the state, and the gap between the runs does not widen. Streaming thus handles a whole video frame by frame in fixed memory, without retraining, for about 5\% more error.

\subsection{Ablation of the token mixer}
\label{sec:ablation}

\begin{table}[t]
\centering
\caption{\textbf{Ablation of the token mixer.} \ours{}-L, 10k steps. Validation loss: mean over steps 6k--10k (fluctuation 0.6--1.1); peak memory at $192\times640$, 4 frames. The position encoding matters more than the operator; two-pool uses the least memory.}
\label{tab:ablation}
\footnotesize
\setlength{\tabcolsep}{3pt}
\begin{tabular}{@{}lccc@{}}
\toprule
mixer + position encoding & val loss$\downarrow$ & train GiB & infer GiB\\
\midrule
Mamba-3 scan~\cite{mamba3} + 2D RoPE & 13.71 & 7.57 & 4.75\\
two-pool~\cite{ssmtrack} (\cref{eq:twopool}) + 2D RoPE & \textbf{13.32} & \textbf{7.03} & \textbf{3.97}\\
two-pool + 1D rotary, $\frac14$ turn & 13.38 & 7.74 & 4.50\\
two-pool + 1D rotary, 1 turn & 13.91 & 7.74 & 4.50\\
two-pool + no encoding & 13.82 & 7.04 & 4.06\\
\bottomrule
\end{tabular}
\end{table}

\Cref{tab:ablation} gives two findings. First, the position encoding matters most: with no encoding, or with a 1D rotary encoding that makes one full turn over the token sequence, the loss is higher (13.82 and 13.91 against 13.32) by more than its fluctuation.
Second, with 2D RoPE the two-pool operator is at least as good as the Mamba-3 scan (13.32 against 13.71, within the fluctuation) and uses 16\% less inference memory, because without the decay $\mathbf{L}$ (\cref{sec:mixer}) it stores only its fixed-size state.

\section{Limitations}
\label{sec:limits}

\begin{itemize}
\item \textbf{Poses are per clip.} Each clip has its own world frame (its first camera); joining a video by aligning overlapping clips with a similarity transform is not evaluated.
\item \textbf{Streaming is inference only;} training it is future work.
\item \textbf{Test data.} No test sequence was used in training, though every test dataset contributed other sequences; for six of eight datasets, all test clips come from one sequence.
\end{itemize}

\section{Conclusion}
\label{sec:conclusion}

\ours{} predicts depth, cameras, flow, segmentation and moving objects in one pass, streams whole videos without retraining, and has the lowest mean depth error and most accurate point clouds of the compared feed-forward methods.

\section*{LLM Usage Statement}
An LLM-based assistant (Claude, Anthropic) was used to draft and edit the text of every section, to retrieve bibliographic entries, to typeset the tables, to draw the pipeline and operator diagrams, and to write the scripts that draw the comparison plot and the appendix plots from the measured numbers and render the two qualitative figures from the models' outputs.
The method, the experiments and every reported number are the authors' own; the authors checked all statements and take full responsibility for the content.

{
    \small
    \bibliographystyle{ieeenat_fullname}
    \bibliography{u4dr}
}

\twocolumn[{\centering\Large\bf Appendix\par\vspace{1.5em}}]
\appendix
\renewcommand{\thesubsection}{\thesection\arabic{subsection}}

This appendix gives the evidence for five design choices that the paper states without it: the decoder (\cref{app:sec:decoder}), the depth-edge refiner (\cref{app:sec:sharpen}), the aspect ratio of the training grids (\cref{app:sec:aspect}), the cosine form of the depth angle and the depth-normal factor (\cref{app:sec:angle}), and the input and loss octaves (\cref{app:sec:octave}).
Each section states the problem or question, the experiment, the result in a figure or table, and the choice the submitted model makes.

\paragraph{Reading the numbers.}
These are development experiments, run before the main comparison.
Most fine-tune \ours{}-S for 2000--10000 steps and score it on the held-out validation fold or on a few in-domain sequences, at a fixed token budget; the protocol is stated with each result.
Numbers are therefore comparable within one table or figure, and not with Tabs.~\ref{tab:main}--\ref{tab:ablation}.
Where a confidence interval is given, it is the 95\% interval of a same-clip bootstrap: 1000 resamples of the clips, each scoring both models.

\paragraph{Notation and metrics.}
$Z$ is the true depth of a pixel and $\hat Z$ the predicted one; $\bP$ and $\hat\bP$ are the true and predicted 3D points.
The depth metrics follow \cref{sec:protocol}: AbsRel is the mean of $|\hat Z-Z|/Z$, LogErr the mean of $|\log(\hat Z/Z)|$, $\delta_{1.25}$ the fraction of pixels whose depth ratio is within 1.25, and boundary F1 the F1 score of the depth edges against the true ones~\cite{moge3}; all four are computed after per-clip median scaling.
The training loss grades depth by four factors (\cref{sec:training}): \emph{logdepth} $\mathcal L_{\mathrm{log}}$, the log-depth error over several scales (\cref{app:eq:laplacian}); \emph{depth angle} $\mathcal L_{\mathrm{ang}}$, the angle between the predicted and true 3D vectors between two pixels (\cref{app:sec:angle1}); \emph{depth length} $\mathcal L_{\mathrm{len}}$, the error in how much log-depth changes between two pixels; and \emph{depth normal} $\mathcal L_{\mathrm{nor}}$, the angle between predicted and true surface normals (\cref{app:sec:normal}).
$G$ is their geometric mean over the factors a clip supports, \cref{eq:G}; it is computed on metric depth without alignment, and lower is better.
Pose AUC@3$^\circ$, flow end-point error (EPE) and segmentation mIoU are those of \cref{sec:protocol}.

\section{Decoder: DPT against the state-space decoder}
\label{app:sec:decoder}

\paragraph{Question.}
DA3 fuses the encoder's four token maps with the convolutional DPT decoder~\cite{dpt}.
The decoder of \cref{sec:mixer} keeps DPT's reassembly into a four-level pyramid and replaces its convolutional fusion by four blocks of the two-pool operator, \cref{eq:twopool}, followed by a GroupNorm.
Is the replacement worth its additional memory?

\paragraph{Experiment.}
At the time of this comparison the decoder blocks used the Mamba-3 scan~\cite{mamba3}; the two-pool operator later replaced it in the mixer and the decoder alike, and \cref{tab:ablation} compares the two operators.
\ours{}-S with either decoder, scored on the held-out validation fold (8 clips per dataset).
The comparison is not controlled: the DPT checkpoint is an earlier run that never saw the five datasets added last; its column is therefore a lower bound.
At \ours{}-L scale the DPT decoder, warm-started from the state-space checkpoint for 50k steps, did not converge on depth, because its zero-initialised residual gates did not open at learning rate $10^{-5}$; no \ours{}-L comparison is therefore available.

\begin{figure}[t]
\centering
\includegraphics[width=\linewidth]{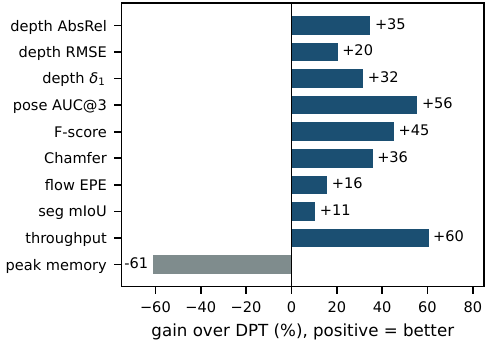}
\caption{\textbf{Decoder comparison on \ours{}-S.} Relative change of the state-space decoder against DPT on the validation fold, signed so that positive is better: AbsRel 0.200 against 0.307, pose AUC@3$^\circ$ 0.557 against 0.358, flow EPE 3.18 against 3.78, mIoU 0.388 against 0.351, peak memory 6106 against 3787\,MB. The state-space decoder is better on every accuracy measure and on throughput, at 61\% more memory.}
\label{app:fig:decoder}
\end{figure}

\paragraph{Result.}
\Cref{app:fig:decoder}: the state-space decoder improves every accuracy measure by 11--56\% and throughput by 60\% (33.7 against 21.0 frames/s), and costs 61\% more peak memory.
On the one test sequence with contiguous video and depth (Sintel \texttt{ambush\_5}), AbsRel is 0.250 with the state-space decoder against 0.299 with DPT.
Part of the gain may come from the newer training data; the direction, however, holds on every measure.

\paragraph{The GroupNorm.}
The decoder's residual stack has no normalisation of the accumulated stream; without the final GroupNorm its output feature has a standard deviation of about 21, against about 1 for DPT.
At that scale the second ReLU of the flow head was negative on 100\% of the pixels; the flow head therefore received no gradient and learned no flow.
The GroupNorm restores a unit scale; the convolutional DPT decoder does not need it.

\paragraph{Choice.} Both \ours{} variants use the state-space decoder with a final GroupNorm.

\section{Depth-edge sharpening}
\label{app:sec:sharpen}

\paragraph{Why edges blur.}
The depth head predicts log-depth at a quarter of the image resolution and upsamples it bilinearly; every depth discontinuity therefore becomes a ramp about four pixels wide: between a surface at 2\,m and one at 10\,m, the boundary pixels receive about 4.5\,m, a point on neither surface.
The loss does not oppose the ramp, and the standard metrics do not see it: on a synthetic 5:1 depth step blurred by a $9\times9$ kernel, AbsRel reads 0.073 and $\delta_{1.25}$ 0.887, while the boundary F1 of \cref{tab:main} falls to 0.106.

\paragraph{Our refiner.}
\ours{} sharpens edges with a refiner of its own, which runs after the depth head.
Three iterations update the predicted log-depth $\zeta=\log\hat Z$ by a residual, $\zeta^{(k+1)}=\zeta^{(k)}+\Delta\zeta^{(k)}$, $k=0,1,2$.
Each update is a $3\times3$ convolution in which neighbour $q$ of pixel $p$ contributes only if their predicted log-depths differ by at most a tolerance threshold $\tau$:
\begin{equation}
\big|\log\hat Z(p)-\log\hat Z(q)\big|\le\tau ,
\label{app:eq:gate}
\end{equation}
the gate being recomputed at every iteration; $p$ itself is always admitted.
A neighbour across a depth edge is therefore excluded, and the two sides of the edge are not averaged.
The refiner runs at three resolutions, with $\tau$ widened by $2^\ell$ at level $\ell$ and two depth populations kept per coarse cell, split at its largest log-depth gap, so that pooling does not average the two sides of an edge either.
Its output layer is initialised to zero, hence training starts from the unrefined prediction, and it trains at $20\times$ the learning rate of the rest of the model (\cref{sec:training}).

\paragraph{Relation to MoGe-3.}
MoGe-3~\cite{moge3} sharpens edges differently: it places each pixel in a voxel $(i,j,\lfloor 256\log Z\rceil)$ and runs a submanifold 3D convolution, which reads a neighbour only if it falls in the adjacent depth bin, \ie, $|\Delta\log Z|\le1/256$.
Our gate, \cref{app:eq:gate}, with $\tau=1/256$ admits the same neighbours as MoGe-3's convolution at the finest level; it differs in operating on the 2D image directly, without MoGe-3's mostly empty voxel grid, in the three resolutions described above, and in a wider $\tau$ (next paragraphs).

\begin{figure}[t]
\centering
\includegraphics[width=\linewidth]{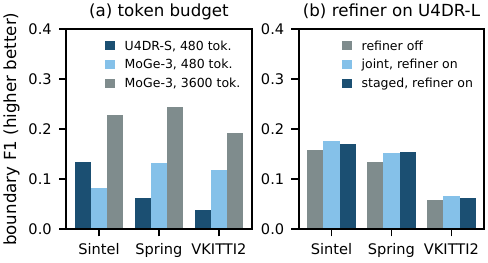}
\caption{\textbf{Boundary F1 of MoGe-3 and of our refiner.} (a) \ours{}-S at 480 tokens against MoGe-3 at 480 and at its default 3600 tokens, on the same clips; the token count matters most, since at our 480 tokens MoGe-3 loses most of its edge lead. (b) \ours{}-L without our refiner, with it trained jointly, and with it trained alone for 4000 steps before joint training (staged); the refiner raises boundary F1 on all three datasets, trained jointly or staged.}
\label{app:fig:sharpen}
\end{figure}

\paragraph{Most of MoGe-3's edge lead is token count.}
\Cref{app:fig:sharpen}(a): run at our budget of 480 tokens, MoGe-3 loses 0.07--0.15 of boundary F1 on each sequence, 60--75\% of its lead over us, and falls below \ours{}-S on Sintel (0.082 against 0.134).
More tokens sharpen \ours{} too, at a cost in $\delta_{1.25}$: on Sintel, raising \ours{}-S from 480 to 1920 tokens raises boundary F1 by 0.079 and lowers $\delta_{1.25}$ by 0.183.

\paragraph{The tolerance threshold $\tau$ must exceed the model's own depth noise.}
At $\tau=1/256$ the gate rejected 56--62\% of the neighbours that lie on the same surface, because the prediction's own pixel-to-pixel noise exceeds one bin.
Raising $\tau$ to two bins ($0.0078$) on \ours{}-S raises boundary F1 by 3.6\% on average over Sintel, Spring and VKITTI2 (by 9.1\% on VKITTI2) and lowers the mean LogErr over seven members by 0.5\%.

\paragraph{Training order.}
\Cref{app:fig:sharpen}(b): trained jointly with the rest of \ours{}-L for 8000 steps, the refiner raises boundary F1 by 12.0\%, whereas the shared features drift and LogErr worsens on all three sequences.
Training the refiner alone for 4000 steps first, then jointly, keeps $+10.5\%$ boundary F1 and lowers LogErr by 2.1\%; the refiner itself contributes $+14.1\%$ boundary F1 on that checkpoint.

\paragraph{Choice.} The refiner of \cref{app:eq:gate} with $\tau=2/256$, three levels, two depth populations per cell, trained staged.

\section{Aspect ratio of the training grid}
\label{app:sec:aspect}

\paragraph{Question.}
Every earlier training grid was landscape ($384\times1280$, 3.33:1), and frames were stretched to it.
Test videos come in every shape, from 0.75:1 portrait (DyCheck) to 3.3:1 (KITTI-2015).
Which presentation should training use so that the model is accurate on undistorted frames of any shape?

\paragraph{Experiment.}
Four \ours{}-S models, each trained for 8000 steps at an equal budget of about 1920 tokens, differ only in how training frames are shaped: stretched to $384\times1280$; stretched to $608\times800$ (1.32:1); stretched to one of seven grids from 3.33:1 to 0.30:1 drawn per clip; or fitted to the grid of that pool closest to its own proportions and padded, never stretched.
Each model is scored on 12 test clips per dataset, presented in four ways (\cref{app:tab:aspect}).

\begin{table}[t]
\centering
\caption{\textbf{Depth error for each training shape and test presentation.} Mean AbsRel of four \ours{}-S models (rows, by how training frames were shaped) on test frames presented in four ways (columns): stretched to $384{\times}1280$ (3.33:1) or $608{\times}800$ (1.32:1), at their true proportions, or fitted to the closest grid and padded. Lower is better, the best of each column in bold. \emph{Rise}: the increase in error from a model's best presentation to true proportions. The model trained on padded frames at their own proportions is the most accurate in every column, and its error depends least on the presentation.}
\label{app:tab:aspect}
\setlength{\tabcolsep}{4pt}
\small
\begin{tabular}{@{}l cccc r@{}}
\toprule
& \multicolumn{4}{c}{test frames} & \\
\cmidrule(lr){2-5}
trained on & \makecell{3.33:1\\str.} & \makecell{1.32:1\\str.} & \makecell{true\\prop.} & \makecell{own,\\padded} & rise \\
\midrule
3.33:1, stretched & 0.172 & 0.229 & 0.226 & 0.231 & $+31\%$ \\
1.32:1, stretched & 0.171 & 0.175 & 0.192 & 0.196 & $+12\%$ \\
7 grids, stretched & 0.170 & 0.176 & 0.181 & 0.185 & $+6.9\%$ \\
own aspect, padded & \textbf{0.166} & \textbf{0.173} & \textbf{0.175} & \textbf{0.175} & $+5.4\%$ \\
\bottomrule
\end{tabular}
\end{table}

\paragraph{Result.}
A model trained on one grid is accurate only near that grid: shown frames at their true proportions, the 3.33:1 model's error rises by 31\% over its best presentation, with DyCheck rising from 0.21 to 0.53.
Training on seven stretched shapes reduces that penalty to 6.9\% but keeps a stretch prior per grid.
Keeping each frame's own proportions removes the stretch altogether; this model is the most accurate in every presentation (\cref{app:tab:aspect}) and is the best on all eight members on the training objective at true proportions, most clearly on the portrait and square members, DyCheck and MOVi-F.
The padding is excluded from every loss; the principal point is shifted by the pad offset.

\paragraph{Choice.} Each clip is fitted to the closest grid of a fixed pool, centred and padded, never stretched (\cref{sec:training}).
The pool holds seven grids of 3.33:1 to 0.30:1 at about 1920 tokens for \ours{}-S, and seven of 3.47:1 to 0.29:1 at about 1000 tokens for \ours{}-L.

\section{Depth angle and depth normal}
\label{app:sec:angle}

Two of the four depth factors of $G$, \cref{eq:G}, compare directions rather than depth values: the depth angle (\cref{app:sec:angle1}) and the depth normal (\cref{app:sec:normal}).

\subsection{Depth angle as one minus the cosine}
\label{app:sec:angle1}

\paragraph{Problem.}
MoGe-3's depth-angle loss stops learning from pixel pairs whose predicted direction is wrong by more than $90^\circ$.
Can a loss learn from those pairs too, without letting a few bad pixels dominate?

\begin{figure}[t]
\centering
\includegraphics[width=\linewidth]{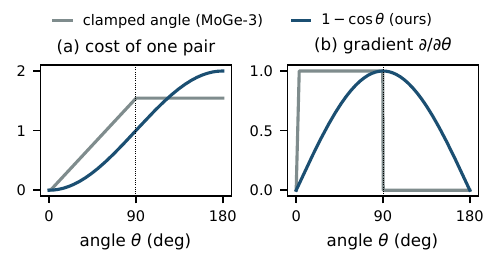}
\caption{\textbf{Two forms of the depth angle.} Cost and gradient of one pixel pair against the angle between the predicted and the true 3D difference vectors, for the clamped smooth-$\ell_1$ angle of MoGe-3, \cref{app:eq:moge}, and for ours, \cref{app:eq:cos}. MoGe-3's clamped form gives no gradient to pairs turned by more than $90^\circ$; the cosine form gives them the largest.}
\label{app:fig:angle}
\end{figure}

\paragraph{MoGe-3's clamped angle.}
For pixels $p$ and $q$, let $\Delta\hat\bP=\hat\bP(q)-\hat\bP(p)$ be the predicted 3D vector between their points and $\Delta\bP$ the true one; the depth angle is the angle between them, $\theta=\operatorname{atan2}\big(\|\Delta\hat\bP\times\Delta\bP\|,\;\Delta\hat\bP\cdot\Delta\bP\big)$.
MoGe-3~\cite{moge3} uses it in its edge loss: for horizontal and vertical neighbours $\delta\in\{x,y\}$ of an $H\times W$ point map with validity mask $m_\delta$,
\begin{equation}
\mathcal L_{\mathrm{MoGe}}=\frac{1}{2\max(H,W)}\sum_{\delta\in\{x,y\}}\operatorname*{mean}_{p}\;m_\delta(p)\,\mathrm{sm}_\beta\big(\bar\theta_\delta(p)\big),
\label{app:eq:moge}
\end{equation}
with the clamped angle $\bar\theta_\delta(p)=\mathrm{clamp}\big(\theta_\delta(p),\theta_{\min},\theta_{\max}\big)$, $\theta_{\min}=0.1^\circ$, $\theta_{\max}=90^\circ$, and the smooth $\ell_1$ $\mathrm{sm}_\beta(e)=e^2/(2\beta)$ for $e<\beta$ and $e-\beta/2$ otherwise, $\beta=3^\circ$.
The clamp bounds each pair's cost, so that one bad pixel cannot dominate.
Past $\theta_{\max}=90^\circ$, however, the clamped cost is constant, and the most wrongly oriented pairs receive no gradient (\cref{app:fig:angle}, grey).

\paragraph{Our cosine form.}
We replace the clamped, smoothed angle of \cref{app:eq:moge} by one minus its cosine, as in \cref{sec:training}:
\begin{equation}
\mathcal L_{\mathrm{ang}}=\frac{1}{|\mathcal S|}\sum_{s\in\mathcal S}\frac12\sum_{\delta\in\{x,y\}}\operatorname*{mean}_{p\in\mathcal V_{\delta,s}}\big(1-\cos\theta_{\delta,s}(p)\big),
\label{app:eq:cos}
\end{equation}
where $\theta_{\delta,s}(p)$ is the angle for the pixel $s$ pixels away in direction $\delta$, $\mathcal S=\{1,2,4,\dots,128\}$, and the mean runs over the valid pairs $\mathcal V_{\delta,s}$ only; each pair is further weighted down where the ground-truth angle is below its own noise.
Against \cref{app:eq:moge}, the per-pair cost changes, and the spans extend from one pixel to 128.
Each pair still costs at most 2, and no pixel therefore dominates without a clamp; the cost rises up to $180^\circ$, and the gradient $\partial(1-\cos\theta)/\partial\theta=\sin\theta$ is largest at $90^\circ$, exactly where the clamped form has none (\cref{app:fig:angle}, blue).
The cosine comes from the dot product, and no $\arccos$ enters the loss.

\paragraph{Result of the cosine form.}
\ours{}-S trained for 4000 more steps with \cref{app:eq:cos} leaves $G$ within $\pm0.7\%$ on Sintel, Spring and VKITTI2, and lowers the ripple on flat ground-truth surfaces by 3.0--3.4\% on all three; the run had no control for its extra steps.
We keep it because it has no threshold to set and orders every pair up to $180^\circ$.

\paragraph{Choice.} The depth angle is \cref{app:eq:cos}.

\subsection{Depth normal as a fourth factor}
\label{app:sec:normal}

\paragraph{Problem.}
$G$ with three factors (logdepth, depth angle, depth length) ranked \ours{}-S first on Sintel, yet its surface normals were worse than those of a flat plane at the median depth: 1.034 against 0.991\,rad mean angle error.
Can $G$ detect wrong surface normals, and does training on them improve the normals?

\paragraph{The depth-normal factor.}
The depth angle compares one difference vector at a time and does not see a surface that ripples.
We therefore add the angle between predicted and true surface normals as a fourth factor $\mathcal L_{\mathrm{nor}}$, with normals from the cross product of the two difference vectors at each span of \cref{sec:training}.
Under four factors, \ours{}-S's lead over Any4D on Sintel shrinks from 34\% to 26\%: the metric now sees the defect.

\paragraph{Training on the depth normal.}
Retraining only the depth head and the refiner of \ours{}-S on the four-factor $G$ (10000 steps) lowers the mean normal error from 59.3$^\circ$ to 54.0$^\circ$ on Sintel, 47.4$^\circ$ to 44.1$^\circ$ on Spring and 31.8$^\circ$ to 30.9$^\circ$ on VKITTI2, and $G$ by 5.9, 2.9 and 1.8\%; logdepth rises by 0.7--3.4\%.
At \ours{}-L scale, 10000 steps on the four-factor $G$ lower the depth angle by 3.7\% (7 members) and the normal error by 5.3\% (5 members), raise logdepth by 2.6\%, and leave $G$ within its interval.

\paragraph{Choice.} $G$ has four factors, the depth normal included, as in \cref{sec:training}.

\section{Input octave and loss octave}
\label{app:sec:octave}

Two multi-scale choices with similar names act at opposite ends of the network: the \emph{loss octave} grades the prediction at every scale, and the \emph{input octave} feeds the image at several scales.
They are not equivalent, because the encoder, with its patch embedding and 2D RoPE, does not commute with shrinking the image.

\subsection{Loss octave}
\label{app:sec:lossoct}

\paragraph{Problem.}
A loss that compares only neighbouring pixels sees fine detail but not the shape of a whole object.
Does grading every factor at every scale, from one pixel to 128, improve $G$?

\paragraph{Method.}
The depth angle, depth length and depth normal compare each pixel with the pixels $s\in\{1,2,4,\dots,128\}$ to its right and below, each span counted once (\cref{sec:training}).
Logdepth is graded by octave too: with the log error $e=\log\hat Z-\log Z$ decomposed into a $2\times$ Laplacian pyramid of detail levels $d_0,\dots,d_{K-1}$ and the global mean $d_K$,
\begin{equation}
\mathcal L_{\mathrm{log}}=\frac{1}{K+1}\sum_{k=0}^{K}\overline{|d_k|},
\label{app:eq:laplacian}
\end{equation}
so a pure scale error $\delta$ costs $|\delta|/(K+1)$ and every scale has one equal vote ($K+1=11$ on Sintel).
Raising the vote of the global level to 11 was tested on \ours{}-L and rejected: it raised AbsRel by 2.3\%.

\begin{table}[t]
\centering
\caption{\textbf{Loss octave on \ours{}-S.} Every factor graded at every span against logdepth per pixel and the normal at 1\,px, after 10000 steps; native-GT protocol, mean over the members carrying each factor. The loss octave lowers $G$ and every orientation factor, and costs 0.7\% in logdepth.}
\label{app:tab:octave}
\footnotesize
\setlength{\tabcolsep}{3pt}
\begin{tabular}{@{}lrrr@{}}
\toprule
quantity (members) & before & loss octave & change\\
\midrule
$G$, four factors (3) & 0.2688 & \textbf{0.2664} & $-0.9\%$\\
logdepth, \cref{app:eq:laplacian} (8) & \textbf{0.0633} & 0.0638 & $+0.7\%$\\
depth angle, \cref{app:eq:cos} (7) & 0.2988 & \textbf{0.2939} & $-1.6\%$\\
depth length (3) & 0.0850 & \textbf{0.0849} & $-0.1\%$\\
depth normal, spans 1--128 (5) & 0.6504 & \textbf{0.6441} & $-1.0\%$\\
AbsRel (8) & \textbf{0.2210} & 0.2213 & $+0.1\%$\\
\bottomrule
\end{tabular}
\end{table}

\paragraph{Result of the loss octave.}
\Cref{app:tab:octave}: grading every factor at every span lowers the four-factor $G$ by 0.9\% and every orientation factor, at a 0.7\% rise in logdepth; AbsRel does not move.

\paragraph{Choice.} Every factor is graded at every span, and logdepth by \cref{app:eq:laplacian}.

\subsection{Input octave}
\label{app:sec:inputoct}

\paragraph{Problem.}
A model trained at one token budget degrades when it is run with fewer tokens, as on a long or high-resolution video.
Does training at several input scales keep it accurate at every budget?

\paragraph{Method.}
Each training clip is served at a linear scale of 0.5, 0.71 or 1 of its grid in each dimension, drawn per clip, \ie, at a quarter, half or all of its token budget, with its proportions and padding unchanged.
The model then sees the same scene at several apparent sizes, and is meant to stay accurate when run with fewer tokens than it was trained with.

\begin{figure}[t]
\centering
\includegraphics[width=\linewidth]{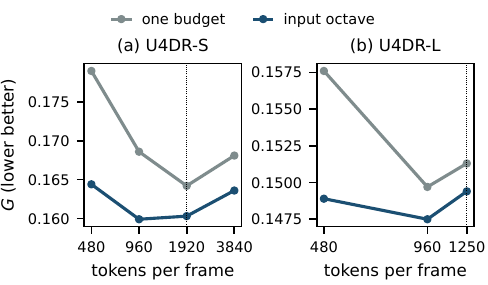}
\caption{\textbf{Depth error against the input token budget.} $G$ (\cref{eq:G}, lower is better) over the eight test members, read at several token budgets, for a model trained at one budget and the same model continued with the input octave; dotted: the full budget of the protocol. (a) \ours{}-S, 10000 steps: the input octave (blue) lowers $G$ at every budget, by 2.3\% at the trained 1920 tokens and by 8.2\% at 480. (b) \ours{}-L, 8000 steps: the same holds, by 1.3\% at the trained 1250 tokens and by 5.6\% at 480. In both, the gain is largest at the fewest tokens: training at several input scales makes the model robust to running with fewer tokens than it was trained with.}
\label{app:fig:octave}
\end{figure}

\paragraph{Result of the input octave.}
\Cref{app:fig:octave}: on \ours{}-S, $G$ falls by 2.3\% at the trained budget of 1920 tokens and by 8.2\% at a quarter of it; an input-off control continued for 7500 steps moved by at most 0.3\%; the gain is therefore the input octave and not the extra steps.
On \ours{}-L, $G$ falls by 1.3\% at the full budget of 1250 tokens [$-1.9$, $-0.6$] and by 5.6\% at 480 tokens, where the model trained at one budget degrades.
This run has no control arm, and its gain at the full budget comes from the two members read with the fewest tokens, MOVi-F and DyCheck; on Sintel, Spring and VKITTI2 it costs about 1\%.
At 2000 steps the input octave still cost 0.9\% at the trained budget; the gain at that budget appears only with longer training.
Training at mixed budgets is also cheaper, 4.3 against 7.1\,s per step on \ours{}-L.

\paragraph{Choice.}
Both \ours{}-S and \ours{}-L are trained with the input octave at scales $\{0.5, 0.71, 1\}$.

\end{document}